\documentclass[a4paper,fleqn]{cas-dc}

\usepackage[nomath]{lmodern}
\usepackage{pifont}
\usepackage{booktabs}
\usepackage{float}
\newcommand{\cmark}{\ding{51}}%
\newcommand{\xmark}{\ding{55}}%
\usepackage[authoryear]{natbib}
\usepackage{amsmath}
\hypersetup{pdfauthor={Haoyue Zhang et al.}}

\begin{document}
\let\WriteBookmarks\relax
\def\floatpagepagefraction{1}
\def\textpagefraction{.001}

\shorttitle{Unified three-tracer PET/CT lesion segmentation}

\shortauthors{H. Zhang et al.}

\title[mode=title]{MM-PET-AI: Unified Whole-Body Lesion Segmentation across FDG, DOTATATE, and PSMA PET/CT}

\author[1]{Haoyue Zhang}
\fnmark[1]
\author[1]{Alesia Vazquez-Quiroga}
\fnmark[1]
\author[1]{Fahmida Haque}
\author[1]{Esther Mena}
\author[2]{Evrim B Turkbey}
\author[1]{Jorge A. Carrasquillo}
\author[1]{M. Liza Lindenberg}
\author[7]{Charalampos S. Floudas}
\author[3]{Rosandra N. Kaplan}
\author[4]{Elizabeth M. Hill}
\author[5]{Karel Pacak}
\author[6]{Svetlana D. Pack}
\author[1]{Frank I. Lin}
\author[1]{Peter L. Choyke}
\author[1]{Baris Turkbey}
\author[1]{Stephanie Harmon}
\cormark[1]
\ead{stephanie.harmon@nih.gov}

\affiliation[1]{organization={Molecular Imaging Branch, National Cancer Institute, National Institutes of Health},
    city={Bethesda}, state={MD}, country={USA}}
\affiliation[2]{organization={Clinical Center, National Institutes of Health},
    city={Bethesda}, state={MD}, country={USA}}
\affiliation[3]{organization={Pediatric Oncology Branch, National Cancer Institute, National Institutes of Health},
    city={Bethesda}, state={MD}, country={USA}}
\affiliation[4]{organization={Lymphoid Malignancies Branch, National Cancer Institute, National Institutes of Health},
    city={Bethesda}, state={MD}, country={USA}}
\affiliation[5]{organization={Eunice Kennedy Shriver National Institute of Child Health and Human Development, National Institutes of Health},
    city={Bethesda}, state={MD}, country={USA}}
\affiliation[6]{organization={Laboratory of Pathology, National Cancer Institute, National Institutes of Health},
    city={Bethesda}, state={MD}, country={USA}}
\affiliation[7]{organization={Center for Immuno-Oncology, National Cancer Institute, National Institutes of Health},
    city={Bethesda}, state={MD}, country={USA}}

\cortext[1]{Corresponding author. Postal address: NIHBC 41 BG RM A101I, 41 Center Dr, Bethesda, MD 20892, USA.}
\fntext[1]{These authors contributed equally to this work.}

\begin{abstract}
Whole-body PET/CT interpretation is laborious, and spatially dispersed lesions and heterogeneous radiotracer biodistribution create a need for generalizable automated segmentation. We developed MM-PET-AI, a unified framework combining shared cross-tracer learning with modality-specific encoding and anatomical and local-lesion supervision across $^{18}$F-fluorodeoxyglucose (FDG), $^{68}$Ga-dodecanetetraacetic acid--tyrosine$^{3}$-octreotate (DOTATATE), and $^{18}$F/$^{68}$Ga-labeled prostate-specific membrane antigen (PSMA) ligands. We used 2,814 whole-body PET/CT scans from heterogeneous public and institutional cohorts spanning 12 tumor types, divided into 1,832 training, 450 validation, and 532 test scans. MM-PET-AI uses asymmetric PET and CT transformer encoders, bidirectional global-context exchange, a PET-local convolutional branch, and a shared segmentation decoder. Joint supervision combines structure-aware lesion segmentation, scan-level lesion presence, radiotracer classification, and CT-derived organ pseudo-labels. Training from scratch is followed by small-lesion fine-tuning using component-based patch sampling and an auxiliary PET-local head. Compared with four convolutional or transformer baselines and nnU-Net, MM-PET-AI achieved a mean Dice similarity coefficient (DSC) of 0.602 and intersection over union of 0.510, versus DSCs of 0.537 for nnU-Net and 0.514 for 3D U-Net. Scan-level sensitivity, specificity, precision, and F1-score were 89.0\%, 74.2\%, 91.3\%, and 90.1\%, respectively. Per-tracer DSCs were 0.655 for FDG ($n=315$), 0.598 for DOTATATE ($n=28$), and 0.514 for PSMA ($n=189$). Tracer classification achieved 91.0\% accuracy, 84.5\% balanced accuracy, and 86.0\% macro-F1. External DSCs were 0.642 on DEEP-PSMA and 0.564 on QIN-Breast, versus 0.630 and 0.522 for nnU-Net. One shared model supports automated whole-body tumor quantification without supplied tracer labels or organ masks at inference. Trained weights and a one-command inference tool are publicly available at \url{https://github.com/NIH-MIP/MM-PET-AI}.
\end{abstract}


\begin{NoHyper}
\maketitle
\end{NoHyper}
\hypersetup{pdfauthor={Haoyue Zhang et al.}}

\section{Introduction}
Positron emission tomography/computed tomography (PET/CT) is a dual imaging modality technique that combines functional information about biological processes in tissues with anatomical information \citep{Bi2021RecurrentFusion}. PET/CT is commonly used in clinical oncology for detection, staging, monitoring, and treatment response assessment in oncology \citep{introBoellaard2015,introFendler2023}. Its value extends beyond identifying individual lesions: delineating disease throughout the imaged body supports quantitative characterization of tumor burden and longitudinal imaging analysis \citep{mtLeung2024}. PET imaging uses a diverse range of radiotracers labeled with positron-emitting radioisotopes as molecular probes to visualize and quantify specific biochemical processes and molecular targets in vivo, supporting disease imaging and treatment planning \citep{Phelps2000MolecularImaging,Franquet2022MolecularImaging}. For example, $^{18}$F-fluorodeoxyglucose (FDG) depicts glucose metabolism across many malignancies, prostate-specific membrane antigen (PSMA) -targeted radioligands enable imaging of prostate cancer, and $^{68}$Ga-DOTATATE depicts somatostatin-receptor expression in neuroendocrine tumors \citep{introBoellaard2015,introFendler2023,introHope2023}. These tracer families include FDA-approved agents used in established U.S. nuclear medicine practice, making their inclusion particularly relevant to the clinical applicability of a unified segmentation framework \citep{PETNET2026FDGLabel,introFendler2023,introHope2023}. However, tracer-dependent differences in biological targeting and physiological uptake complicate lesion detection and limit model generalization, motivating the development of segmentation tools that operate across different tracers within a common computational framework \citep{Dexl2026AutoPET,Franquet2022MolecularImaging}. 

Whole-body lesion delineation is a practical obstacle to scalable quantitative PET/CT analysis. Manual contouring is laborious, particularly when lesions are numerous and spatially dispersed, and is affected by reader variability \citep{mtLeung2024}. Automated segmentation could facilitate consistent extraction of lesion volumes and uptake measures for research and clinician-reviewed assessment. However, high uptake alone does not identify malignancy: normal biodistribution varies with tracer type and anatomical location, and benign processes may also accumulate tracer \citep{introFendler2023,introHope2023}. Small lesions and lesions adjacent to physiologically active organs further complicate delineation. A useful segmentation system must therefore interpret uptake together with anatomy while preserving local spatial detail.

Deep learning has advanced automated PET/CT analysis through volumetric segmentation networks, multi-modal fusion, semi-supervised transfer learning, and learning from heterogeneous annotations \citep{Isensee2021,Oreiller2022HECKTOR,Zhang2021DoDNet,VazquezQuiroga2026JNM,Zhang2025RSNA}. Although multi-radiotracer PET lesion segmentation models are being developed, existing approaches have largely focused on FDG and PSMA \citep{mtLeung2024,mtDexl2026,Constantino2025-bk}, with recent efforts extending coverage to additional tracers such as Fibroblast Activation Protein Inhibitor (FAPI) \citep{Mahmoud2025Multitracer}. Together, these studies establish the feasibility of automated lesion analysis across several molecular imaging domains, while illustrating distinct choices between shared parameters, tracer-specific pipelines, and adaptive specialization. To our knowledge, no published model jointly segments lesions on F[18]-FDG, F-[18] and Ga[68]-PSMA, and Ga[68]-DOTATATE PET/CT without tracer-dependent model selection at inference, highlighting the need for systematic assessment in this three-tracer setting. This three-tracer combination spans different molecular targets, physiological uptake patterns, and disease populations. Cohort diversity is equally important: developing and evaluating across common and uncommon disease settings is needed to show where shared modeling succeeds and where errors remain.

To address this gap, we propose MM-PET-AI, a unified multitask framework for fully automatic whole-body lesion segmentation on F[18]-FDG, F-[18] and Ga[68]-PSMA, and Ga[68]-DOTATATE PET/CT. Each scan supplies one PET/CT pair to a single set of segmentation parameters. Tracer identity is learned as an auxiliary training target rather than supplied as an input for model selection, so neither tracer labels nor organ masks are required at inference.

The principal contributions are:
\begin{itemize}
\item \textbf{Unified segmentation across three tracer families.} We train one model with shared segmentation parameters on FDG, DOTATATE, and PSMA, extending pooled multi-tracer learning beyond the FDG/PSMA combinations studied previously.
\item \textbf{A PET/CT architecture combining global, anatomical, and local cues.} Asymmetric PET and CT Vision Transformer encoders exchange global context at multiple depths and are complemented by a PET-local convolutional branch and CT-derived organ pseudo-label supervision. In ablation, the PET-local branch produced the largest validation gain.
\item \textbf{Component-aware small-lesion training.} Component-based patch sampling, an instance-weighted loss, and a context-conditioned auxiliary PET-local head add explicit small-lesion supervision alongside the whole-lesion objective.
\item \textbf{Evaluation across a heterogeneous cohort with external testing.} Using 2,814 scans from 14 public and institutional protocols, we evaluate on 532 held-out scans against CNN, Transformer, and nnU-Net baselines, with tracer- and protocol-level analyses and external FDG and PSMA testing on 299 scans from DEEP-PSMA and QIN-Breast.
\item \textbf{Open, ready-to-use release.} We release the trained model and source code with a single-command inference tool that takes a PET/CT pair and returns a lesion mask and predicted tracer, requiring no tracer label, organ mask, or retraining. The model can also be used as a standalone tracer classification tool for FDG, DOTATATE, and PSMA.
\end{itemize}

\section{Related Work}
\subsection{PET/CT segmentation}
Whole-body lesion segmentation must distinguish pathological uptake from physiological activity over a large anatomical field of view. Much of the available benchmark evidence concerns FDG and PSMA PET/CT. The autoPET III challenge, held at MICCAI 2024, combined FDG scans from T\"ubingen with PSMA scans from Munich and evaluated generalization to additional tracer--center combinations \citep{mtDexl2026}. This design exposes an important distinction: a system evaluated on multiple tracers may use shared parameters, independent tracer-specific models, or transfer learning between domains. These alternatives are reviewed below, together with segmentation studies involving other radiotracers.

\subsection{Dual Encoder architectures}
Dual-encoder architectures process two inputs or two feature types in parallel streams and fuse them before decoding. They have been applied to PET denoising and to lesion segmentation in several imaging modalities. TiDE-Net, a time-guided dual-encoder ResUNet for PET denoising, fuses spatial and channel attention to combine local and global context \citep{Tan2026-tp}. For colonoscopy images, parallel CNN and Vision Transformer (ViT) encoders extract multilevel local features and long-range pixel correlations \citep{Lewis2023-sc}. SIB-UNet pairs a downsampling encoder with a second encoder for global features and uses a selective fusion module to weight the two feature types \citep{Li2024-uy}. In PET/CT, separate encoders allow uptake and anatomy to be represented with modality-specific capacity before fusion.

\subsection{Multi-tracer PET/CT modeling}
\label{sec:multitracer_review}
Multi-tracer modeling encompasses different learning and deployment settings. In pooled training, scans from several tracers update a shared segmentation network, although each examination supplies only one PET volume and its CT. Tracer-specific systems maintain independent segmentation parameters, sometimes using an image-based classifier to select the appropriate model. Cross-tracer transfer adapts a source model to a new tracer. A further setting combines multiple PET acquisitions from the same patient as simultaneous inputs (Table~\ref{tab:multitracer_literature}).

Leung et al. demonstrated shared learning across FDG and PSMA with DeepSSTL, which jointly optimized an nnU-Net backbone using completely annotated FDG source data and incompletely annotated PSMA target data \citep{mtLeung2024}. Their evaluation covered six cancer types, including external FDG head-and-neck and breast cohorts. The study also showed that simply combining FDG and PSMA data could increase detection while increasing false discoveries relative to PSMA-only training; semi-supervised refinement and radiomics-based filtering improved that trade-off. In autoPET III, Rokuss et al. developed a shared ResEncL nnU-Net pipeline with multimodal pretraining, PET/CT misalignment augmentation, and auxiliary organ segmentation \citep{mtRokuss2024}. Its organ task supplied anatomical context for interpreting tracer-dependent physiological uptake, including in lesion-negative scans.

Other FDG/PSMA systems explicitly preserve separate models. Kalisch et al. used coronal and sagittal PET maximum-intensity projections (MIPs) to classify the tracer, then routed the PET/CT pair to an FDG-specific or PSMA-specific nnU-Net ensemble; anatomical labels supported segmentation through multitask supervision \citep{autopet3}. Constantino et al. also developed tracer-specific pipelines, combining MIP-derived lesion information with volumetric predictions; their released implementation provides separate FDG and PSMA models \citep{Constantino2025-bk}. Specialization permits tracer-dependent representations but requires maintaining multiple models and, when metadata are unavailable, reliable model selection. Shared training consolidates deployment and allows knowledge transfer across tracers, but requires balanced learning across tracer populations.

Transfer learning provides a third strategy. Fang et al.'s mmSAM used $^{18}$F-PSMA as its primary training domain and evaluated transfer to FDG and $^{68}$Ga-PSMA, both directly and after separate target-domain fine-tuning \citep{mtFang2026}. Its evaluation used bounding-box prompts derived from reference masks, addressing prompted delineation rather than fully automatic lesion detection. Acquisition-level fusion addresses a different question: on paired FDG/PSMA DEEP-PSMA scans, Johnson and Papie\.{z} compared independent tracer-specific nnU-Nets with early and intermediate fusion, and fusion did not consistently outperform the independent models \citep{mtJohnson2026}.

Tracer-specific studies provide a foundation for unified modeling. For 18-[F]FDG PET/CT models, Bi et al. proposed a recurrent fusion network that interrogates PET and T features to imporve segmentation of non-small-cell lung cancer \citep{Bi2021RecurrentFusion}. Haque et al. expanded FDG segmentation by developing a pan-cancer model for whole-body $^{18}$F-FDG lesion segmentation across diverse clinical cohorts \citep{Haque2025FDG}. A recent review also highlighted advances in AI-assisted lesion segmentation for 18[F]-FDG PET/CT, while identifying generalizability and validation as persistent challenges \citep{Safarian2025FDGAI}. In a separate tracer domain, they trained a $^{68}$Ga-DOTATATE nnU-Net on pheochromocytoma and paraganglioma and tested it in additional neuroendocrine-tumor and olfactory-neuroblastoma cohorts \citep{Haque2024-bu}. These studies established lesion segmentation across different disease populations within individual tracer domains. Wang et al. proposed cascaded lesion localization and segmentation for $^{18}$F-fluciclovine PET/CT in recurrent prostate cancer \citep{Wang2023-cw}, and Blanc-Durand et al. applied a three-dimensional U-Net to $^{18}$F-FET brain PET in glioma \citep{Blanc-Durand2018-fn}. Each of these models addresses a single tracer.

More recently, Shu et al.'s ProMoE jointly addressed FDG, $^{18}$F/$^{68}$Ga-PSMA, and $^{18}$F-FAPI with a prototype-driven mixture of experts \citep{mtShu2026}. Anatomical and tracer-specific physiological priors guide expert routing within a shared framework, and the evaluation included prior-guided transfer to an unseen CD70-targeting tracer. Its reliance on tracer-dependent priors differs from learning tracer-discriminative features through an auxiliary prediction task.

Building on tracer-specific studies and prior shared-model approaches, MM-PET-AI follows the pooled-training setting with FDG, DOTATATE, and PSMA. Each input contains one PET/CT pair; all tracers share the same segmentation parameters, and tracer identity is an auxiliary training target rather than an inference-time routing input. The methodological focus is the combination of asymmetric PET/CT encoders, multidepth context exchange, anatomical supervision, and component-aware local supervision for small lesions.

\begin{table*}[t]
\centering
\small
\setlength{\tabcolsep}{4pt}
\caption{Representative multi-tracer modeling strategies. ``Shared'' refers to segmentation parameters learned across tracers.}
\label{tab:multitracer_literature}
\begin{tabular}{p{0.17\textwidth}p{0.19\textwidth}p{0.23\textwidth}p{0.33\textwidth}}
\toprule
Study & Tracers & Learning strategy & Interpretation of multi-tracer evidence \\
\midrule
DeepSSTL [1] & FDG, PSMA & Shared semisupervised adaptation & Joint source/target learning with unequal annotation completeness \\
Rokuss et al.\ [2] & FDG, PSMA & Shared nnU-Net & Organ supervision and multimodal pretraining; autoPET III technical report \\
Kalisch et al.\ [3] & FDG, PSMA & Independent ensembles & MIP classifier selects a tracer-specific segmenter; autoPET III technical report \\
Constantino et al.\ [4] & FDG, $^{68}$Ga-PSMA & Tracer-specific pipelines & MIP and volumetric information combined within each tracer's pipeline \\
mmSAM [5] & $^{18}$F-PSMA, FDG, $^{68}$Ga-PSMA & Source training and target fine-tuning & Reference-derived box prompts; cross-tracer transfer evaluation \\
Johnson and Papie\.{z} [6] & Paired FDG and PSMA & Independent models versus image fusion & Multiple acquisitions per patient; distinct from pooled single-examination training \\
ProMoE [7] & FDG, PSMA, FAPI; CD70 transfer & Shared framework with routed experts & Anatomical and tracer-specific priors guide expert selection \\
MM-PET-AI (this work) & FDG, DOTATATE, PSMA & Shared dual-encoder segmenter & One PET/CT pair per input; auxiliary tracer prediction without tracer-based routing \\
\bottomrule
\end{tabular}

\vspace{2pt}
\begin{minipage}{0.92\textwidth}
\footnotesize
References: [1] \citealp{mtLeung2024}; [2] \citealp{mtRokuss2024}; [3] \citealp{autopet3}; [4] \citealp{Constantino2025-bk}; [5] \citealp{mtFang2026}; [6] \citealp{mtJohnson2026}; [7] \citealp{mtShu2026}.
\end{minipage}
\end{table*}

\section{Methodology}
\label{sec:method}

\begin{figure*}[t]
    \centering
    \includegraphics[width=\textwidth]{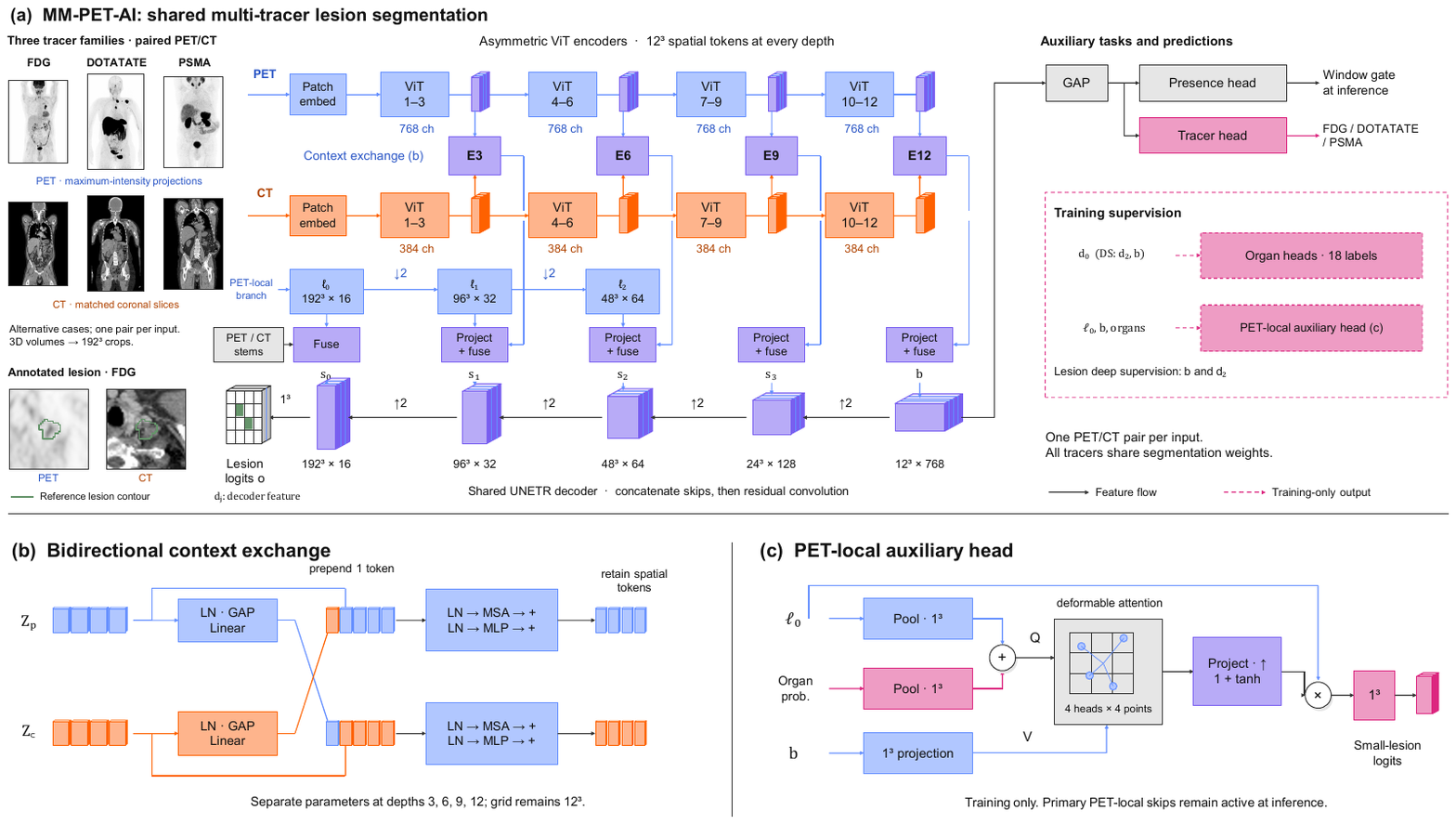}
    \caption{MM-PET-AI architecture. (a) Independent PET (cyan) and CT (magenta) ViT encoders supply features at depths 3, 6, 9, and 12 to bidirectional context adapters. Projected features and PET-local convolutional skips feed a shared lesion decoder; bottleneck heads predict lesion presence and tracer type. (b) Each adapter prepends an opposite-modality global summary to the original spatial tokens, applies a residual transformer block, and retains the spatial tokens. (c) The training-only PET-local auxiliary head combines local features, predicted organ probabilities, and fused bottleneck context for small-lesion supervision. Dashed paths denote training-only outputs. Each input contains one PET/CT pair; display projections illustrate measured volumes, and green contours mark reference lesions.}
    \label{fig:architecture}
\end{figure*}

\subsection{Problem Formulation and Framework Overview}
Whole-body multi-tracer lesion segmentation requires a model to combine radiotracer activity with anatomical context while accommodating substantial variation in lesion size and tracer biodistribution. PET and CT provide complementary inputs, but their information serves different purposes: PET highlights uptake patterns, whereas CT supplies spatial and tissue context for interpreting those patterns. The proposed MM-PET-AI framework (Figure~\ref{fig:architecture}) therefore maintains modality-specific representations during encoding and integrates them at several depths before reconstructing a shared lesion prediction.

Let $X=[X_{\mathrm{PET}},X_{\mathrm{CT}}]\in\mathbb R^{2\times D\times H\times W}$ denote a co-registered image pair and $Y\in\{0,1\}^{D\times H\times W}$ its reference lesion mask. The primary task is to estimate voxel probabilities $p=\sigma(f_\theta(X))$, where $f_\theta$ produces lesion logits and $\sigma$ is the sigmoid function. The same model is trained across FDG, DOTATATE, and PSMA scans. Available training annotations also include a scan-level label (yes/no lesions present), a tracer label, and CT-derived anatomical pseudo-labels. These auxiliary targets guide representation learning; the inference inputs remain the PET and CT volumes.

The architecture comprises asymmetric ViT encoders, bidirectional context adapters, a PET-local convolutional branch, and a shared UNETR decoder. Transformer features supply patch-wide context, local convolutions preserve spatial detail, and anatomical supervision guides interpretation of normal uptake. Multitask heads supervise segmentation, scan-level classification, and anatomy; an additional PET-local head targets small lesions during fine-tuning. Feature dimensions for each component are summarized in Supplementary Section~S5 and Supplementary Table~S6. Augmentation and optimization settings appear in Section~\ref{sec:implementation}.

\subsection{Asymmetric Modality-specific Transformer Encoders}
The PET and CT streams use independent three-dimensional ViT encoders with a common patch geometry. Each $192\times192\times192$ input patch is divided into non-overlapping $16\times16\times16$ voxel patches, producing $N=12^3=1728$ tokens per modality, as in UNETR \citep{Hatamizadeh2022UNETR}. The PET encoder follows the ViT-Base configuration \citep{Dosovitskiy2021ViT} (768-dimensional embedding, 12 layers, 12 heads), and the CT encoder follows the ViT-Small configuration \citep{Touvron2021DeiT} (384-dimensional embedding, 12 layers, 6 heads). The larger PET representation allocates more capacity to uptake features, while the CT representation provides a lower-dimensional anatomical stream for fusion.

Features $Z_m^{(l)}\in\mathbb R^{N\times C_m}$ are extracted at layers $l\in\{3,6,9,12\}$ for modality $m$, with batch indices omitted. All retain the same token-grid resolution; projection and upsampling subsequently construct the spatial scales required by the decoder. Each modality also supplies a shallow full-resolution convolutional feature map for the highest-resolution skip connection.

Cross-modality adapters operate on the extracted features after encoding. Patch embeddings and internal transformer blocks remain modality-specific, with their weights optimized jointly with the fusion and decoding modules.

\subsection{Bidirectional Cross-modality Context Exchange}
A separate bidirectional adapter at each selected depth makes cross-modality context available to the decoder skips and bottleneck. Layer normalization and spatial averaging produce a global token for each modality. A linear projection maps this summary to the receiving embedding dimension; the projected token is prepended to the receiving modality's original sequence and processed by a residual transformer block.

For modality $m$ and the opposite modality $\bar m$, the operation at depth $l$ is
\begin{equation}
\begin{aligned}
 g_m^{(l)} &= \operatorname{GAP}\!\left(\operatorname{LN}(Z_m^{(l)})\right),\\
 \widetilde Z_m^{(l)} &= T_m^{(l)}\!\left(
 [P_{\bar m\to m}^{(l)}g_{\bar m}^{(l)};Z_m^{(l)}]\right)_{\mathrm{spatial}}.
\end{aligned}
\label{eq:modality_fusion}
\end{equation}
Here, $P_{\bar m\to m}^{(l)}$ is the cross-modality projection, semicolons denote concatenation, and the spatial subscript retains the $N$ spatial tokens after discarding the prepended token. Each $T_m^{(l)}$ contains pre-normalized multi-head self-attention and a feed-forward block, both with residual connections. The attention head dimension is 64, and the feed-forward width is twice the receiving embedding dimension. Separate parameters are used for the two directions and four depths.

The adapter conditions PET features on a CT summary, and CT features on a PET summary while preserving their spatial token layouts. This exchange supplies global context within the patch, rather than a dense matrix of cross-modal spatial correspondences. Aligned spatial information is combined by subsequent feature concatenation.

\subsection{PET Local-detail Branch and Multiscale Decoding}
\subsubsection{Local Feature Preservation}
Because each transformer token summarizes $16^3$ voxels, finer features are needed to reconstruct small lesions and boundaries. A PET-only convolutional path therefore retains uptake detail independently of the ViT tokenization.

The local path produces $\ell_0$, $\ell_1$, and $\ell_2$ with 16, 32, and 64 channels at full, half, and quarter resolution. Each block contains two $3^3$ convolutions with group normalization and ReLU. Downsampling uses stride 2 in the first convolution; remaining convolutions use stride 1, all with padding 1. Group normalization uses the largest channel divisor no greater than 32. Learnable $1^3$ projections align local features with the skip widths. This pathway operates during both training and inference.

\subsubsection{Skip Fusion and Reconstruction}
Following UNETR \citep{Hatamizadeh2022UNETR}, modality-specific projection-up blocks convert the layer-3, layer-6, and layer-9 token maps after context exchange into half-, quarter-, and eighth-resolution features (32, 64, and 128 channels), which, together with the 16-channel shallow features, form four skip levels. Denoting the PET and CT features at level $j$ by $u_j^{\mathrm{PET}}$ and $u_j^{\mathrm{CT}}$, with $j=0$ at full resolution, the PET-local features are injected at the three finest levels:
\begin{equation}
 s_j=\mathcal B_j\!\left([u_j^{\mathrm{PET}};
 u_j^{\mathrm{CT}};Q_j\ell_j]\right),\qquad j=0,1,2,
\label{eq:skip_fusion}
\end{equation}
where $Q_j$ is a $1^3$ channel projection and $\mathcal B_j$ comprises two $3^3$ convolution--group-normalization--ReLU operations; $s_3$ is constructed from PET and CT features alone. At the final transformer depth, both modality features are projected to 768 channels and fused into the shared bottleneck:
\begin{equation}
 b=\mathcal B_b\!\left([Q_{\mathrm{PET}}\widetilde F_{\mathrm{PET}}^{(12)};
 Q_{\mathrm{CT}}\widetilde F_{\mathrm{CT}}^{(12)}]\right),
\label{eq:bottleneck_fusion}
\end{equation}
where $\widetilde F_m^{(12)}$ is the reshaped attended token map and $\mathcal B_b$ uses two $3^3$ convolutions to reduce 1536 concatenated channels to 768. Four UNETR upsampling blocks combine $b$ successively with $s_3$, $s_2$, $s_1$, and $s_0$, each doubling the spatial resolution, and a final $1^3$ convolution maps the full-resolution feature to one lesion logit per voxel. Two additional lesion heads operate on the bottleneck and quarter-resolution decoder feature, providing deep supervision after trilinear interpolation to the reference-mask resolution.

\subsection{Multitask Anatomical and Scan-level Supervision}
The globally averaged 768-dimensional bottleneck feeds two linear heads: one predicts lesion presence and the other predicts FDG, DOTATATE, or PSMA. These tasks encourage disease-sensitive and tracer-discriminative representations. Crops inherit their parent scan's labels, including lesion presence even when a crop contains no lesion. The presence target therefore describes the parent scan rather than crop occupancy.

CT-derived TotalSegmentator \citep{Wasserthal2023TotalSegmentator} pseudo-labels supply spatial supervision through 17 anatomical groups plus background, spanning head-and-neck (brain, salivary glands, thyroid), thoracic, abdominal, and pelvic organs, as well as the axial and proximal appendicular skeleton. Bilateral structures, such as the kidneys, are merged into a single label. Pseudo-label generation, the structure-to-group mapping, and quality control are described in Supplementary Section~S2 and Supplementary Table~S2. An 18-channel head predicts anatomy from the final decoder feature; two additional heads provide deep supervision at the bottleneck and quarter-resolution decoder feature.

The probabilities of the predicted organ also condition the auxiliary local attention module. Organ labels impose no hard restriction on lesion location, and organ masks are not needed at inference.

\subsection{Context-conditioned PET-local Auxiliary Head}
A separate auxiliary head adds direct small-lesion supervision to the full-resolution PET-local feature $\ell_0$. Its deformable attention module combines local detail with bottleneck and predicted anatomical context. Average-pooled $\ell_0$ is projected to 16 channels on the bottleneck grid; a projection of pooled organ probabilities is added to form the query. The bottleneck is independently projected to a 16-channel value map.

At each coarse-grid query, four heads predict four sampling offsets and softmax-normalized weights per head. Offsets use $0.5\tanh(\cdot)$ in normalized coordinates, with sample locations clipped to the grid and values obtained by trilinear interpolation. Context aggregation and local modulation are
\begin{equation}
\begin{aligned}
 c_h(q)&=\sum_{k=1}^{4}a_{hk}(q)\,\mathcal V_h(r_q+\Delta r_{hk}(q)),\\
 \widetilde\ell_0&=\ell_0\odot\left[1+\tanh\!\left(\operatorname{Up}(c)\right)\right],
\end{aligned}
\label{eq:local_gate}
\end{equation}
where $r_q$ is the reference coordinate, $\Delta r_{hk}$ is a learned offset, $\mathcal V_h$ denotes sampling from the projected value map for head $h$, and the weights $a_{hk}$ sum to one over sampling points. The concatenated head outputs are projected to form $c$, which is upsampled to full resolution. Element-wise modulation can attenuate or amplify the local features while retaining their spatial layout.

A $1^3$ convolution maps $\widetilde\ell_0$ to auxiliary logits. Coarse-grid sampling followed by full-resolution modulation limits the spatial cost of attention. Gradients reach the local branch, bottleneck, and predicted organ context. The auxiliary output is used only during training; at inference it is disabled, while the PET-local skips remain active.

\subsection{Component-aware Training and Joint Objective}
\subsubsection{Small-lesion Targets and Sampling}
Uniform foreground-voxel sampling favors larger lesions. We instead identify 26-connected components in the resampled full-volume mask and choose positive crop centers by sampling a component, then a voxel within it. Approximately one third of centers come from non-lesion voxels with positive normalized PET intensity, within the CT-foreground-cropped volume. Positive sampling is uniform over components, with probability 0.15 of restricting the pool to small lesions when available.

A component is designated small when its physical volume is at most 10~mL, using the 3~mm isotropic voxel spacing. Eligibility depends on volume and is not restricted to specific anatomical regions. Component identifiers and small-lesion labels are determined before cropping, carried through the shared spatial transforms, and retained when calculating supervision for the transformed patch. This prevents a cropped fragment of a large lesion from being relabeled as a small lesion. Inverse-size weights are then recalculated from the visible voxels of each eligible component. A two-voxel dilation of the transformed small-lesion mask defines the surrounding region for local background supervision.

\subsubsection{Structure-aware Lesion Loss}
The primary objective combines boundary emphasis, region overlap, and focal supervision. For target $y$ and probabilities $p=\sigma(o)$, neighborhood disagreement defines the spatial weights:
\begin{equation}
\begin{aligned}
 w&=1+5\left|\operatorname{AvgPool}_{7^3}(y)-y\right|,\\
 \mathcal L_{\mathrm{str}}&=\tfrac12\mathcal L_{\mathrm{BCE}}^w
 +\mathcal L_{\mathrm{IoU}}^w+\mathcal L_{\mathrm{Dice\text{-}focal}}.
\end{aligned}
\label{eq:structure_loss}
\end{equation}
The pooling kernel has stride 1 and padding 3. For each patch, the two weighted terms are
\begin{equation}
\begin{aligned}
 \mathcal L_{\mathrm{BCE}}^w&=\frac{\sum_i w_i\,\operatorname{BCE}(o_i,y_i)}{\sum_i w_i+\varepsilon},\\
 \mathcal L_{\mathrm{IoU}}^w&=1-\frac{\sum_i w_i p_i y_i+1}
 {\sum_i w_i(p_i+y_i-p_i y_i)+1},
\end{aligned}
\label{eq:weighted_losses}
\end{equation}
Here, $i$ indexes voxels, $\varepsilon=10^{-8}$, and weighted terms are averaged over patches. Dice--focal adds per-patch soft Dice and voxel-wise binary focal losses with equal weights, focal exponent 2, and foreground weight 0.75. Dice uses an unsquared denominator, numerator smoothing 0, and denominator smoothing $10^{-5}$. The main and both interpolated lesion deep-supervision outputs use this criterion.

\subsubsection{Instance-balanced and Auxiliary Losses}
A complementary instance-weighted focal loss reduces the dependence of small-lesion supervision on voxel count. Each visible eligible component receives total positive weight one by assigning weight $1/n_k$ to its $n_k$ voxels. Background voxels within the dilated focus region receive equal weights normalized to total weight 2 per patch; other voxels have zero weight. With these weights denoted by $v_i$, the loss is
\begin{equation}
 \mathcal L_{\mathrm{small}}=
 \frac{\sum_i v_i(1-p_{t,i})^2\operatorname{BCE}(o_i,y_i)}
 {\sum_i v_i},
\label{eq:instance_loss}
\end{equation}
Here, $p_{t,i}=p_i$ for lesion voxels and $1-p_i$ for background. Only patches with nonzero total weight contribute. This balances eligible components while limiting the aggregate penalty for nearby false positives.

The PET-local auxiliary head uses the eligible small-lesion mask. Its loss $\mathcal L_{\mathrm{aux}}$ equally combines Dice--focal and the instance-weighted criterion in Eq.~\ref{eq:instance_loss}. Dice--focal is evaluated only on patches containing eligible lesions, with focal exponent 2 and foreground weight 0.25. Dice pools over the selected batch, uses squared predictions in the denominator, and smooths the numerator and denominator by $10^{-5}$. The primary head retains the complete lesion target.

\subsubsection{Multitask Optimization}
The full training objective combines segmentation, classification, anatomy, and small-lesion supervision:
\begin{equation}
\begin{aligned}
\mathcal L={}&\mathcal L_{\mathrm{str}}^{(0)}
 +0.1\sum_{j=1}^{2}\mathcal L_{\mathrm{str}}^{(j)}\\
 &+0.1\mathcal L_{\mathrm{presence}}+0.1\mathcal L_{\mathrm{tracer}}\\
 &+\mathcal L_{\mathrm{organ}}^{(0)}
 +0.05\sum_{j=1}^{2}\mathcal L_{\mathrm{organ}}^{(j)}\\
 &+0.05\mathcal L_{\mathrm{small}}+0.05\mathcal L_{\mathrm{aux}}.
\end{aligned}
\label{eq:total_loss}
\end{equation}
Superscript 0 denotes the main output; 1 and 2 denote bottleneck and quarter-resolution supervision. Presence uses binary focal loss with exponent 2 and overall multiplier 0.25. Tracer cross-entropy uses weights $(0.5,4.0,1.0)$ for FDG, DOTATATE, and PSMA. Organ losses combine softmax Dice and cross-entropy, including background. All components remain trainable during fine-tuning; both small-lesion terms have weight 0.05. Section~\ref{sec:implementation} details the augmentation and staged optimization schedule.

\subsection{Whole-volume Prediction}
Overlapping $192^3$ windows are assembled by Gaussian-weighted logit blending. Before blending, windows with lesion-presence probability below 0.1 have segmentation logits set to $-100$. The assembled logits pass through a sigmoid and are thresholded at 0.5.

Window classification logits are broadcast over their spatial support, blended, and spatially averaged; sigmoid and softmax yield scan-level lesion-presence and tracer probabilities, and the most probable class is the predicted tracer.

\subsection{Statistical Analysis}
Segmentation performance was evaluated at the scan and lesion levels. Segmentation quality was summarized by the mean per-scan Dice similarity coefficient (DSC) and intersection over union (IoU). Scans in which experts identified no lesions were included: an empty prediction against an empty reference scores 1, whereas a nonempty prediction against an empty reference scores 0 regardless of the number of FPs. MM-PET-AI and the four single-encoder baselines were evaluated on the 3-mm resampled grid; nnU-Net was evaluated with its own pipeline.

Scan-level detection was derived for every method from the final binary lesion mask. A lesion-positive scan was a true positive (TP) if at least one predicted voxel overlapped the reference and a false negative (FN) otherwise. A lesion-negative scan was a false positive (FP) if any lesion voxel was predicted and a true negative (TN) otherwise. Sensitivity, specificity, precision, F1, and accuracy were computed from these scan-level counts on the test set.

For lesion-level analysis, masks were dilated with a two-voxel-radius spherical element and eroded with a one-voxel-radius element, and 26-connected components \citep{silversmith2021cc3d} were extracted to define individual predicted lesions. A reference component was TP if it overlapped the prediction and FN otherwise; predicted components without reference overlap were FP. 
To relate errors to clinically used uptake and burden measures, maximum and mean standardized uptake value (SUVmax, SUVmean), total tumor volume (TTV, mL), and total lesion uptake (TLU $=$ SUVmean $\times$ TTV) \citep{Haque2025FDG} were calculated from the predicted and reference masks. For each tracer, metric, and pair of outcome groups (TP, FP, FN), lesion measurements were summarized by their median within each scan, and paired scan-level medians were compared with two-sided Wilcoxon signed-rank tests, with Holm correction across all paired comparisons (RStudio 2026.09.0).

To evaluate model performance with respect to lesion size, reference components were grouped by volume ($\le 0.5$, $0.5$--$1$, $1$--$10$, and $>10$~mL); lesion-level sensitivity was the fraction of reference components detected in each group, and FP components were grouped by their own volume. Uncertainty was estimated by patient-clustered bootstrap resampling (2,000 resamples) of the 440 patients contributing the 532 test scans, and 95\% percentile confidence intervals (CIs) are reported. Paired differences between MM-PET-AI and the single-encoder baselines were computed within each resample, with two-sided bootstrap $p$-values. For the organ-specific error analysis, CT-derived pseudo-labels were mapped to the PET grid by nearest-neighbor interpolation, and each FP or FN component was assigned to the anatomical group with the greatest non-background voxel overlap; components without organ overlap remained unassigned.
The three-class (FDG, DOTATATE, PSMA) tracer classification model performance was evaluated by calculating the confusion matrix, per-class recall, precision, and F1, together with overall accuracy, balanced accuracy (mean per-class recall), and macro-F1 (mean of the three per-class F1 scores) on the test set.
\section{Experiments and Results}

\subsection{Datasets}
Public and institutional FDG, PSMA, and DOTATATE cohorts were used to develop and evaluate the model (Table~\ref{tab:population_table}). In total, 2,814 scans were used, divided into 1,832 training, 450 validation, and 532 test scans.

\begin{table*}[t]
\centering
\caption{Internal PET/CT cohorts. Institutional PSMA protocols used $^{18}$F-DCFPyL; AutoPET PSMA includes $^{68}$Ga- and $^{18}$F-labeled PSMA ligands.}
\label{tab:population_table}
\small
\begin{tabular*}{\textwidth}{@{\extracolsep{\fill}}llcrr}
\toprule
Protocol & Disease & Source & Patients & Scans \\
\midrule
\multicolumn{5}{l}{\textit{$^{18}$F-FDG}} \\
AutoPET FDG & Lymphoma, melanoma, lung cancer, negative controls & Public & 900 & 1,014 \\
FDG Negative & Lesion-negative scans & Institutional & 58 & 58 \\
Head and Neck & Head and neck cancer & Public & 281 & 281 \\
Multiple Myeloma & Multiple myeloma & Institutional & 38 & 73 \\
OS-NK-GD2 & Osteosarcoma, neuroblastoma, GD2 solid tumors & Institutional & 27 & 62 \\
PCa-Mets & Metastatic prostate cancer & Institutional & 40 & 42 \\
PHEO & Pheochromocytoma, paraganglioma & Institutional & 41 & 179 \\
\midrule
\multicolumn{5}{l}{\textit{$^{68}$Ga-DOTATATE}} \\
NET & Gastroenteropancreatic neuroendocrine tumors & Institutional & 9 & 12 \\
ONB & Olfactory neuroblastoma & Institutional & 9 & 17 \\
PPGL DOTATATE & Pheochromocytoma, paraganglioma & Institutional & 36 & 124 \\
\midrule
\multicolumn{5}{l}{\textit{$^{18}$F/$^{68}$Ga-PSMA}} \\
AutoPET PSMA & Prostate carcinoma & Public & 378 & 598 \\
PCa BCR & Biochemically recurrent prostate cancer & Institutional & 193 & 193 \\
PCa HR & High-risk prostate cancer & Institutional & 97 & 101 \\
METS-PSMA & Metastatic recurrent prostate cancer & Institutional & 60 & 60 \\
\midrule
Total & & & 2,167 & 2,814 \\
\bottomrule
\end{tabular*}
\end{table*}
The internal data comprise seven FDG, three DOTATATE, and four PSMA protocols. Three are public: AutoPET FDG \citep{Gatidis2022-aa}, a multi-institutional head and neck FDG cohort \citep{Vallieres2017-ja}, and AutoPET PSMA. The remaining institutional cohorts were drawn from clinical trials in multiple myeloma, pediatric and young-adult solid tumors, prostate cancer, pheochromocytoma and paraganglioma, neuroendocrine tumors, and olfactory neuroblastoma, and include longitudinal examinations acquired during treatment. Institutional reference annotations were produced by nuclear medicine physicians by manual contouring, semi-automated region growing, or threshold-based delineation followed by expert review, depending on the protocol; DOTATATE annotation details were reported previously \citep{Haque2024-bu}. Cohort-level acquisition, treatment, and annotation details, including clinical trial identifiers, are given in Supplementary Section~S6.

\subsubsection{External Validation}
Two public datasets were used for external validation. QIN-Breast PET/CT images (99 scans, 43 patients) were acquired before treatment and after each of two treatment cycles before surgery; only scans with approved AI lesion segmentations and a Likert score of 3 or greater were included \citep{Li2016QINBreast, Murugesan2023AIMI}. The DEEP-PSMA cohort consists of 100 patients, each contributing one FDG and one PSMA examination acquired before $^{177}$Lu-PSMA treatment (200 scans); PSMA scans used either $^{68}$Ga- or $^{18}$F-labeled ligands.

\subsection{Experimental details}
\label{sec:implementation}
\subsubsection{Preprocessing and Patch Sampling}
PET and CT volumes were reoriented to RAS and resampled to 3~mm isotropic spacing using linear interpolation for images and nearest-neighbor interpolation for masks. CT values were clipped to $[-175,250]$~HU and mapped to $[0,1]$; PET values were normalized as $\operatorname{clip}(\mathrm{SUV},0,15)/15$, based on prior work \citep{Bi2023HCT}. CT-based foreground cropping and zero-padding provided a minimum $192^3$-voxel extent. This deterministic preprocessing was shared across training, validation, and testing.

Training patches were sampled with the component-based scheme described in Section~\ref{sec:method}. Background centers were drawn uniformly from voxels outside the lesion mask with normalized PET intensity greater than zero, and the other pool was used when the selected pool was empty. Spatial augmentation produced the final $192^3$-voxel training patch.

\subsubsection{Data Augmentation}
Training-only augmentation comprised a shared affine transform and left--right reflection of PET, CT, and masks; PET gain and gamma; Gaussian noise; CT gain and offset; resolution perturbations (blur or downsampling and restoration); and a small simulated CT-to-PET misregistration. Ranges and probabilities are listed in Supplementary Section~S7.

\subsubsection{Training and Small-lesion Fine-tuning}
MM-PET-AI was first trained from random initialization with the multitask objective. Base training used AdamW with learning rate $5\times10^{-5}$, weight decay $10^{-5}$, five warmup epochs starting at $10^{-6}$, and cosine decay for 200 epochs, with two patches per GPU, eight gradient-accumulation steps, and gradient clipping at norm 10; training then continued from the best checkpoint at learning rate $10^{-5}$ with early-stopping patience 30. Checkpoints in base training were selected by validation DSC.

The resulting model was then fine-tuned with small-lesion supervision on four NVIDIA H200 GPUs on NIH Biowulf in two stages. The first stage trained for up to 60 epochs with learning rate $5\times10^{-6}$, one warmup epoch starting at $5\times10^{-7}$, and early-stopping patience 15. The second stage was initialized from the first stage's best checkpoint and used a 120-epoch schedule, learning rate $6\times10^{-6}$, three warmup epochs starting at $6\times10^{-7}$, and patience 30. The first stage used shared-affine, PET-gain, and PET-gamma probabilities of 0.35, 0.30, and 0.15; the second-stage values are given in Supplementary Section~S7.

Both fine-tuning stages optimized all parameters with fresh AdamW state (weight decay $10^{-5}$, $\beta=(0.9,0.999)$, $\varepsilon=10^{-8}$, AMSGrad enabled), cosine learning-rate decay to $10^{-7}$, bfloat16 mixed precision, and gradient clipping at norm 5. A batch of two patches per GPU with two accumulation steps gave a nominal effective batch size of 16. Validation was performed before fine-tuning and after every epoch. Checkpoints were selected by $S=0.8\,\mathrm{DSC}+0.1\,\mathrm{AUC}_{\mathrm{presence}}+0.1\,\mathrm{bAcc}_{\mathrm{tracer}}$ on internal validation, retaining the initial checkpoint if subsequent training did not improve this score. The loss weights were those in Eq.~\ref{eq:total_loss}.

\subsubsection{Inference and Evaluation}
Whole-volume inference followed Section~\ref{sec:method}, using $192^3$ sliding windows with 33\% overlap and Gaussian blending.

\subsection{Comparison methods}
We compared MM-PET-AI with five baselines spanning CNN, Transformer-based, and self-configuring architectures: 3D U-Net \citep{Cicek2016UNet3D}, a residual U-Net (ResU-Net) \citep{Kerfoot2018ResUNet}, UNETR \citep{Hatamizadeh2022UNETR}, SwinUNETR \citep{Hatamizadeh2022SwinUNETR}, and nnU-Net v2 \citep{Isensee2021}. The four single-encoder networks were implemented in MONAI \citep{Cardoso2022MONAI} and trained with the same data splits and preprocessing as MM-PET-AI, receiving PET and CT as a concatenated two-channel input. nnU-Net used its automatically configured 3D full-resolution plan, with the patch size enlarged to $192^3$ voxels to match the other methods and all other settings left at their defaults. The proposed model additionally underwent the small-lesion fine-tuning described in Section~\ref{sec:implementation}. Architecture and training settings for all baselines are summarized in Supplementary Section~S1 and Supplementary Table~S1.

\subsection{Results}
\subsubsection{Quantitative Comparison}
Table~\ref{tab:main_results} compares all six methods on the test set. MM-PET-AI achieves DSC 0.602 and IoU 0.510, the highest among the compared methods. The closest baseline is nnU-Net (DSC 0.537), followed by 3D U-Net (0.514), SwinUNETR (0.504), UNETR (0.496), and ResU-Net (0.450). At the scan level, MM-PET-AI has TP=356, FP=34, TN=98, and FN=44, giving sensitivity 0.890, specificity 0.742, precision 0.913, F1 0.901, and accuracy 0.853. The 95\% CIs are 0.570--0.633 for DSC, 0.479--0.542 for IoU, 0.667--0.815 for specificity, and 0.876--0.923 for F1. In paired comparisons, its DSC is higher by 0.087 (95\% CI 0.061--0.115) than 3D U-Net, 0.098 (0.073--0.126) than SwinUNETR, 0.106 (0.080--0.132) than UNETR, and 0.152 (0.124--0.181) than ResU-Net (all $p<0.001$). Specificity, F1, and accuracy are also significantly higher than for every single-encoder baseline, whereas sensitivity equals that of 3D U-Net (difference 0.000, 95\% CI $-0.018$ to $0.017$). CIs for all methods and metrics are given in Supplementary Table~S3.

\begin{table}[t]
\centering
\caption{Segmentation and scan-level detection on the 532 test scans (400 lesion-positive, 132 lesion-negative). DSC and IoU are mean per-examination scores; detection metrics are derived from the predicted masks. Bold indicates the highest value in each column.}
\label{tab:main_results}
\resizebox{\columnwidth}{!}{%
\begin{tabular}{lccccccc}
\toprule
Method & DSC & IoU & Sens. & Spec. & Prec. & F1 & Acc. \\
\midrule
3D U-Net & 0.514 & 0.426 & \textbf{0.890} & 0.477 & 0.838 & 0.863 & 0.788 \\
ResU-Net & 0.450 & 0.365 & 0.855 & 0.402 & 0.812 & 0.833 & 0.742 \\
SwinUNETR & 0.504 & 0.421 & 0.865 & 0.583 & 0.863 & 0.864 & 0.795 \\
UNETR & 0.496 & 0.414 & 0.840 & 0.561 & 0.853 & 0.846 & 0.771 \\
nnU-Net & 0.471 & 0.379 & 0.844 & 0.500 & 0.836 & 0.840 & 0.758 \\
\textbf{Ours} & \textbf{0.602} & \textbf{0.510} & \textbf{0.890} & \textbf{0.742} & \textbf{0.913} & \textbf{0.901} & \textbf{0.853} \\
\bottomrule
\end{tabular}
}
\end{table}

\begin{table}[t]
\centering
\caption{Tracer classification on the 532 test scans. Per-class recall, precision, and F1 are computed from the three-class confusion matrix over all scans; $n$ is the number of scans of each true tracer. Overall: accuracy (Acc.), balanced accuracy (bAcc., mean per-class recall), and macro-F1 (mF1, mean of the three per-class F1 scores).}
\label{tab:tracer_cls}
\resizebox{\columnwidth}{!}{%
\begin{tabular}{lcccc}
\toprule
Tracer & $n$ & Recall & Precision & F1 \\
\midrule
FDG & 315 & 0.905 & 0.941 & 0.922 \\
PSMA & 189 & 0.952 & 0.874 & 0.911 \\
DOTATATE & 28 & 0.679 & 0.826 & 0.745 \\
\midrule
 & $n$ & Acc. & bAcc. & mF1 \\
\midrule
\textbf{Overall} & 532 & 0.910 & 0.845 & 0.860 \\
\bottomrule
\end{tabular}
}
\end{table}

\subsubsection{Effect of Small-Lesion Fine-Tuning}
Table~\ref{tab:lesion_size} compares MM-PET-AI before and after small-lesion fine-tuning (Section~\ref{sec:implementation}) on the 532 test scans, which contain 10,069 reference lesions. Fine-tuning increased DSC from 0.571 to 0.602 (paired difference 0.031, 95\% CI 0.011--0.050, $p=0.001$) and scan-level sensitivity and specificity from 0.875 and 0.705 to 0.890 and 0.742. Lesion-level sensitivity increased in every volume range, from 86.0\% to 87.2\% overall and from 76.1\% to 77.4\% for lesions of at most 0.5~mL, while FP components increased from 4,463 to 4,958. Lesion-size-stratified detection for the single-encoder baselines is reported in Supplementary Table~S5.

\begin{table}[t]
\centering
\caption{MM-PET-AI without and with small-lesion fine-tuning on the 532 test scans. Lesion sensitivity is the percentage of reference components overlapped by the prediction, by reference-lesion volume (10,069 reference components); FP is the number of predicted components without reference overlap.}
\label{tab:lesion_size}
\resizebox{\columnwidth}{!}{%
\begin{tabular}{lccccccc}
\toprule
 & & \multicolumn{5}{c}{Lesion sensitivity (\%) by volume (mL)} & \\
\cmidrule(lr){3-7}
Model & DSC & $\le$0.5 & 0.5--1 & 1--10 & $>$10 & All & FP \\
\midrule
Reference lesions ($n$) & -- & 3,414 & 1,502 & 4,131 & 1,022 & 10,069 & -- \\
Without small-lesion FT & 0.571 & 76.1 & 91.3 & 90.5 & 93.2 & 86.0 & \textbf{4,463} \\
With small-lesion FT & \textbf{0.602} & \textbf{77.4} & \textbf{91.6} & \textbf{91.8} & \textbf{94.9} & \textbf{87.2} & 4,958 \\
\bottomrule
\end{tabular}
}
\end{table}

\subsubsection{Per-Tracer Analysis}

\begin{figure}[pos=htbp]
    \centering
    \includegraphics[width=\columnwidth]{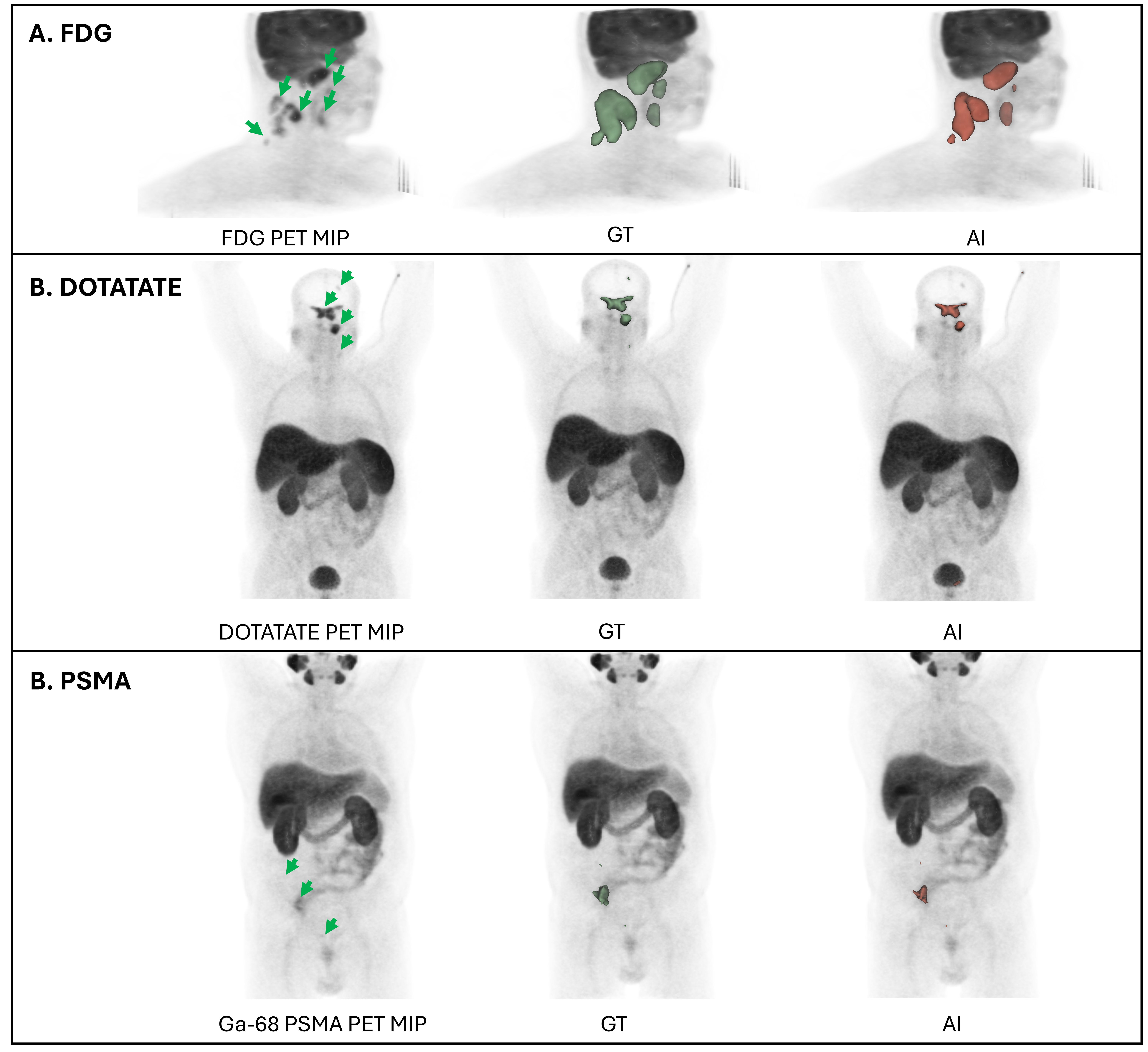}
    \caption{Example MM-PET-AI segmentations shown on maximum intensity projections (MIPs), with reference annotations in green and predictions in red. (A) FDG PET from the head and neck cohort. (B) $^{68}$Ga-DOTATATE PET from the ONB cohort. (C) $^{68}$Ga-PSMA PET from the AutoPET PSMA cohort.}
    \label{fig:example_segmentations}
\end{figure}

Table~\ref{tab:per_tracer} reports segmentation and detection by tracer. DSC is 0.655 for FDG ($n=315$), 0.598 for DOTATATE ($n=28$), and 0.514 for PSMA ($n=189$), with scan-level sensitivities of 0.898, 1.000, and 0.862, respectively. The DOTATATE test set contains a single lesion-negative examination, so its specificity (0.000) is not informative. Figure \ref{fig:example_segmentations} shows an example of the model segmentation outputs for (A) FDG, (B) DOTATATE, and (C) PSMA scans.

\begin{table}[t]
\centering
\caption{Per-tracer results on the test set. The DOTATATE subset contains 27 lesion-positive scans and one lesion-negative examination.}
\label{tab:per_tracer}
\resizebox{\columnwidth}{!}{%
\begin{tabular}{lccccccc}
\toprule
Tracer & $n$ & DSC & IoU & Sens. & Spec. & Prec. & F1 \\
\midrule
FDG & 315 & 0.655 & 0.576 & 0.898 & 0.771 & 0.881 & 0.889 \\
PSMA & 189 & 0.514 & 0.406 & 0.862 & 0.636 & 0.947 & 0.903 \\
DOTATATE & 28 & 0.598 & 0.476 & 1.000 & 0.000 & 0.964 & 0.982 \\
\bottomrule
\end{tabular}
}
\end{table}

The auxiliary tracer head achieves 91.0\% accuracy, 84.5\% balanced accuracy, and macro-F1 0.860 (Table~\ref{tab:tracer_cls}). Per-tracer recalls are 0.905 for FDG, 0.952 for PSMA, and 0.679 for DOTATATE, with F1 scores of 0.922, 0.911, and 0.745. All nine misclassified DOTATATE scans were predicted as FDG.

\begin{figure*}[t]
\centering
\includegraphics[width=\textwidth]{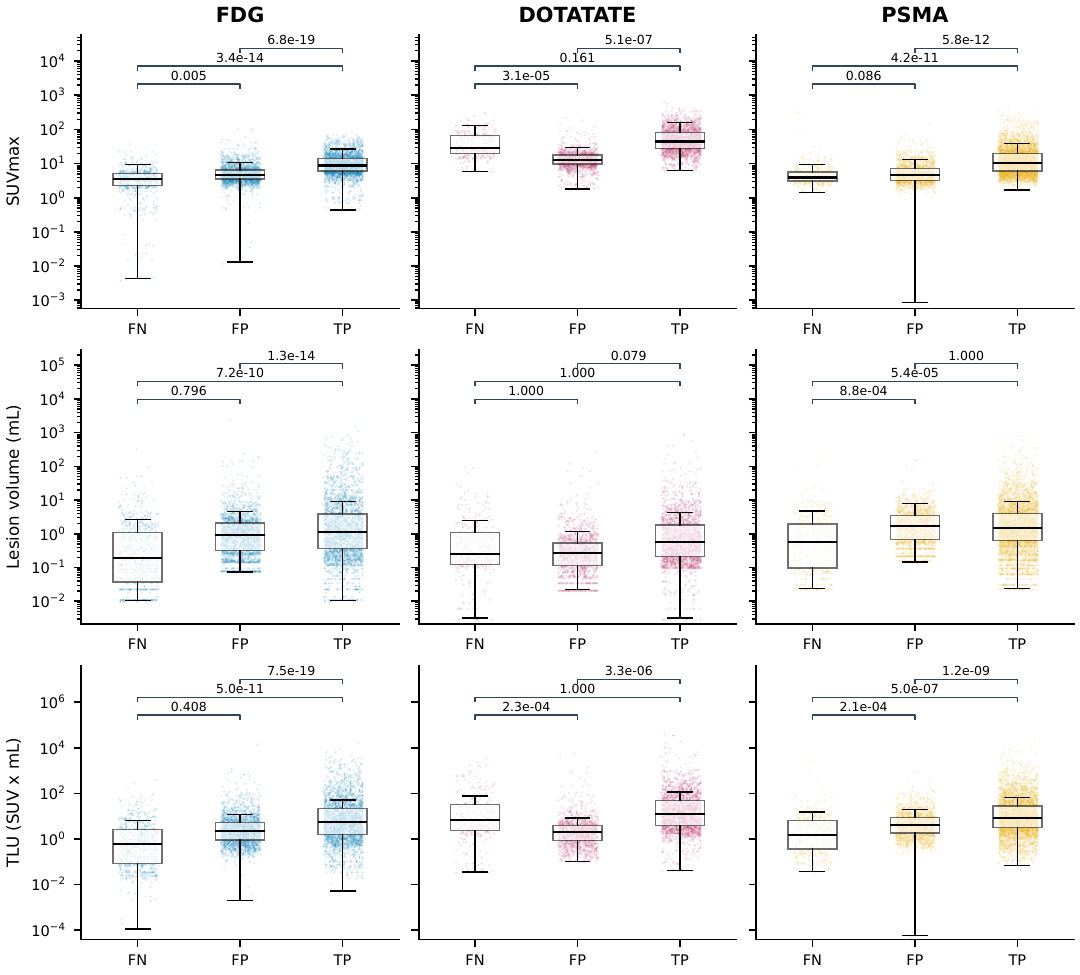}
\caption{Per-lesion SUVmax, lesion volume, and TLU for FN, FP, and TP components in the test set. Points show lesions; boxes show median and interquartile range with 1.5-IQR whiskers, on logarithmic axes. Annotations are Holm-adjusted $p$-values from paired comparisons of examination-level medians.}
\label{fig:SUV_TTV_TLU}
\end{figure*}

Figure~\ref{fig:SUV_TTV_TLU} summarizes 15,027 lesion components from 434 scans: 8,781 TP, 1,288 FN, and 4,958 FP. Median SUVmax for FN, FP, and TP lesions was 3.65, 4.65, and 8.80 for FDG; 28.68, 13.12, and 44.38 for DOTATATE; and 3.92, 4.50, and 10.42 for PSMA. Missed lesions therefore had lower uptake than detected lesions for all three tracers.

\begin{figure*}[t]
\centering
\includegraphics[width=\textwidth]{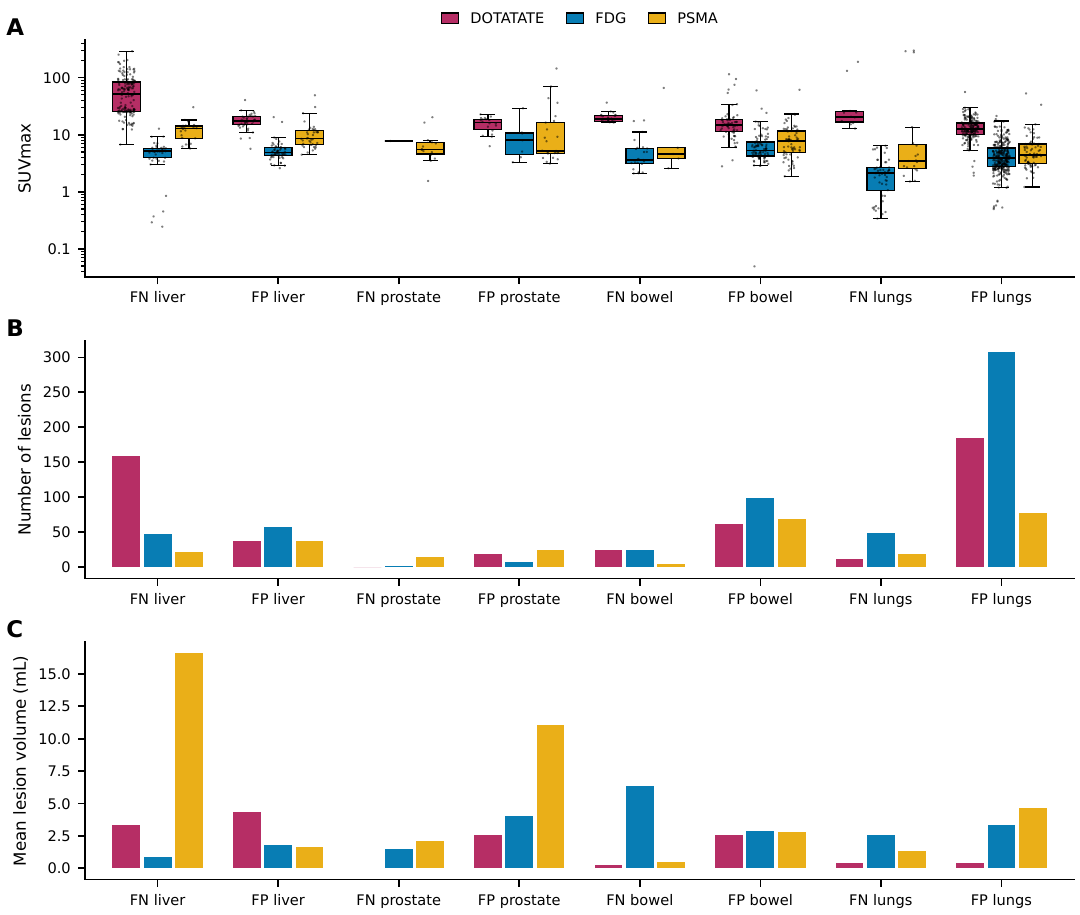}
\caption{FP and FN lesions by anatomical location: (A) mean lesion SUVmax, (B) lesion count, and (C) mean lesion volume. Lesions are assigned to the organ with the greatest overlap in the CT-derived pseudo-labels.}
\label{fig:FPFN_per_organ_charts}
\end{figure*}

Figure~\ref{fig:FPFN_per_organ_charts} shows FP and FN lesions in the liver, prostate, bowel, and lungs. Of the 6,246 FP and FN components in 383 scans, 1,745 did not overlap any anatomical group. Among the four displayed organs, the lungs had the largest FP count for every tracer (FDG 308, DOTATATE 184, PSMA 77). Missed FDG lung lesions had a median SUVmax of 2.1, indicating that the model missed low-uptake tumors. The largest missed lesions were PSMA liver lesions (mean volume 16.6mL, median SUVmax 12.8), and the largest FP components were in the PSMA prostate group (mean volume 11.1mL, median SUVmax 5.2).

\subsubsection{Per-Protocol Analysis}
Table~\ref{tab:per_protocol} reports protocol-specific scores. The highest DSC among the larger protocols was obtained on AutoPET FDG (0.718, $n=201$), followed by PHEO (0.680, $n=30$) and PPGL DOTATATE (0.594, $n=24$). DSC was lower for the institutional prostate cancer protocols (0.392--0.462 for PCa BCR, PCa HR, and METS-PSMA, and 0.226 for PCa-Mets) and for multiple myeloma (0.306) and OS-NK-GD2 (0.200). All five FDG-negative scans were correctly predicted as lesion-free.

\begin{table}[t]
\centering
\caption{Per-protocol performance on the test set. Scan sensitivity is undefined for groups without lesion-positive scans.}
\label{tab:per_protocol}
\resizebox{\columnwidth}{!}{%
\begin{tabular}{lcccc}
\toprule
Protocol & $n$ & DSC & IoU & Scan Sens. \\
\midrule
AutoPET FDG & 201 & 0.718 & 0.657 & 0.940 \\
AutoPET PSMA & 118 & 0.573 & 0.450 & 0.917 \\
Head and Neck & 56 & 0.550 & 0.408 & 0.946 \\
PCa BCR & 38 & 0.400 & 0.346 & 0.654 \\
PHEO & 30 & 0.680 & 0.579 & 0.833 \\
PPGL DOTATATE & 24 & 0.594 & 0.468 & 1.000 \\
PCa HR & 21 & 0.462 & 0.333 & 0.857 \\
METS-PSMA & 12 & 0.392 & 0.292 & 0.833 \\
Multiple Myeloma & 9 & 0.306 & 0.251 & 0.667 \\
OS-NK-GD2 & 9 & 0.200 & 0.137 & 0.667 \\
FDG Negative & 5 & 1.000 & 1.000 & -- \\
PCa-Mets & 5 & 0.226 & 0.146 & 0.600 \\
ONB & 3 & 0.823 & 0.701 & 1.000 \\
NET & 1 & 0.008 & 0.004 & 1.000 \\
\bottomrule
\end{tabular}
}
\end{table}

\subsubsection{Ablation Study}
To quantify the contribution of each component, we added the structure-aware loss, organ supervision, and the PET local-detail branch cumulatively to a dual-encoder baseline and report validation DSC and IoU for each configuration.

Table~\ref{tab:ablation} shows that validation DSC increased from 0.498 with Dice--focal supervision to 0.525 with the structure-aware loss. Adding organ supervision gave 0.520, and adding the PET local-detail branch raised DSC to 0.612 and IoU to 0.516, the largest single gain, indicating the importance of preserving spatial detail alongside transformer features.

\subsubsection{External Validation}
\begin{table}[t]
\centering
\caption{External evaluation on DEEP-PSMA and QIN-Breast.}
\label{tab:per_dataset_external}
\resizebox{\columnwidth}{!}{%
\begin{tabular}{lcccc}
\toprule
\multicolumn{5}{c}{\textbf{DEEP-PSMA}} \\
Model & $n$ & DSC & IoU & Scan Sens. \\
\midrule
Ours & 200 & 0.642 & 0.505 & 0.965 \\
nnU-Net & 200 & 0.630 & 0.490 & 0.980 \\
\midrule
\multicolumn{5}{c}{\textbf{QIN-Breast}} \\
Model & $n$ & DSC & IoU & Scan Sens. \\
\midrule
Ours & 99 & 0.564 & 0.474 & 0.849 \\
nnU-Net & 99 & 0.522 & 0.412 & 0.959 \\
\bottomrule
\end{tabular}
}
\end{table}

Table~\ref{tab:per_dataset_external} reports external results. On DEEP-PSMA, MM-PET-AI achieves DSC 0.642, IoU 0.505, and scan sensitivity 0.965, compared with DSC 0.630 for nnU-Net. By tracer, DSC is 0.567 (IoU 0.440, sensitivity 0.930) on the FDG scans and 0.717 (IoU 0.571, sensitivity 1.000) on the PSMA scans. Tracer classification did not transfer to this cohort: accuracy was 49.0\% (FDG 62/100, PSMA 36/100), with 61 PSMA scans predicted as FDG. On QIN-Breast, MM-PET-AI achieves DSC 0.564 versus 0.522 for nnU-Net and IoU 0.474 versus 0.412, with sensitivity 0.849 versus 0.959 and specificity 0.692 versus 0.385. MM-PET-AI therefore achieves higher overlap on both external cohorts and higher specificity on QIN-Breast, whereas nnU-Net detects more lesion-positive scans.

\begin{table}[h]
\centering
\caption{Ablation study on the validation set. Components are added cumulatively from top to bottom.}
\label{tab:ablation}
\resizebox{\columnwidth}{!}{%
\begin{tabular}{lccccc}
    \toprule
    Model & Struct. Loss & Organ Sup. & Local Branch & DSC & IoU \\
    \midrule
    Dual-encoder baseline (Dice--focal) & \xmark & \xmark & \xmark & 0.498 & 0.405 \\
    + Structure-aware loss & \cmark & \xmark & \xmark & 0.525 & 0.436 \\
    + Organ supervision & \cmark & \cmark & \xmark & 0.520 & 0.429 \\
    + PET local-detail branch (MM-PET-AI) & \cmark & \cmark & \cmark & \textbf{0.612} & \textbf{0.516} \\
    \bottomrule
\end{tabular}
}
\end{table}

\section{Discussion}
The principal finding is that FDG, DOTATATE, and PSMA lesion segmentation can be addressed within one jointly trained PET/CT model. On the internal test set, MM-PET-AI achieved DSC 0.602, exceeding all CNN, Transformer, and nnU-Net baselines, with paired DSC gains of 0.087--0.152 over the single-encoder baselines and higher specificity at equal or higher scan-level sensitivity. On external data, it achieved higher DSC than nnU-Net on both DEEP-PSMA and QIN-Breast, whereas nnU-Net had higher scan-level sensitivity.

Pooling these tracers is challenging because their physiological and pathological uptake patterns differ substantially \citep{Malan2022PSMA, Panagiotidis2017DualTracer, Zhou2024DualTracer, Na2024FDGPSMA}. Prior FDG/PSMA studies have used either shared learning or independent tracer-specific pipelines. DeepSSTL jointly optimized fully and partially annotated images with a semi-supervised approach across six cancer types \citep{mtLeung2024}, whereas other multi-tracer systems use separate tracer-specific segmenters \citep{Constantino2025-bk,autopet3}. ProMoE uses a unified mixture-of-experts framework across FDG, PSMA, and FAPI, with expert routing conditioned on anatomical information and tracer-specific physiological priors drawn from a fixed uptake atlas for the tracer being imaged \citep{mtShu2026}. In contrast, MM-PET-AI requires only the PET and CT volumes at inference: it produces a lesion segmentation and a predicted tracer identity without a tracer label, uptake atlas, organ mask, or manual prompt, and CT-derived organ pseudo-labels are needed only for training. This interface may simplify deployment across heterogeneous imaging workflows. Tracer classification, however, did not generalize to DEEP-PSMA, where most PSMA scans were predicted as FDG, so the tracer output is best regarded as an auxiliary training signal rather than a reliable label in unseen populations.

Small-lesion fine-tuning improved DSC by 0.031 and increased lesion sensitivity in every volume range, at the cost of approximately 11\% more FP components (on average 0.93 FP per scan). Missed lesions had lower SUVmax than detected lesions for all three tracers, and among the displayed organs most FPs occurred in the lungs, consistent with the known difficulty of small, low-uptake lesions and of physiological uptake \citep{Ciarmiello2026TBR, Dexl2026AutoPET, Haque2025FDG, Haque2024-bu}. In the ablation study, the PET local-detail branch produced the largest gain in validation DSC, supporting the use of convolutional features to complement ViT tokens that each summarize $16^3$ voxels, whereas organ supervision alone did not improve validation DSC.

This study has limitations. Across all protocols, there is heterogeneity in manual annotation types between different readers.  Tracer and protocol groups were imbalanced: the DOTATATE test set contains only one lesion-negative examination, and the NET ($n=1$) and ONB ($n=3$) groups are too small for protocol-level conclusions. The proposed model received a fine-tuning stage that the baselines did not, so the comparison reflects complete training pipelines rather than architecture alone. The benefit of joint training relative to separately trained tracer-specific models remains to be established in a matched comparison. Organ-level error attribution depends on the quality of automatically generated pseudo-labels. Prospective studies are needed to assess the effect on clinical workflow.

\section{Conclusion}
MM-PET-AI uses one jointly trained model for whole-body lesion segmentation on FDG, DOTATATE, and PSMA PET/CT and requires only the PET/CT images at inference. Combining asymmetric encoding, cross-modality context exchange, anatomical supervision, and PET-local learning, it achieved DSC 0.602 on the internal test set, compared with 0.537 for the strongest baseline, and higher DSC than nnU-Net on two external cohorts. These results support shared multi-tracer models as a practical route to automated whole-body tumor quantification.

\section*{Ethics approval and consent to participate}
All methods were applied according to the ethical standards enshrined in the Declaration of Helsinki (2013 amendment). This study was conducted after approval of the local ethics committee (NCI, NIH). All participants provided informed consent to participate.

\section*{Funding}
This research was supported in part by the Center for Cancer Research, National Cancer Institute , National Institutes of Health Intramural Research Program project number ZIABC012163. The contributions of the NIH author(s) were made as part of their official duties as NIH federal employees, are in compliance with agency policy requirements, and are considered Works of the United States Government. However, the findings and conclusions presented in this article are those of the author(s) and do not necessarily reflect the views of the NIH or the U.S. Department of Health and Human Services.

\section*{CRediT authorship contribution statement}
\textbf{Haoyue Zhang:} Conceptualization, Methodology, Software, Formal analysis, Validation, Visualization, Writing -- original draft, Writing -- review and editing.
\textbf{Alesia Vazquez-Quiroga:} Conceptualization, Data curation, Methodology, Formal analysis, Investigation, Validation, Writing -- original draft, Writing -- review and editing.
\textbf{Fahmida Haque:} Conceptualization, Data curation, Investigation, Validation, Writing -- review and editing.
\textbf{Esther Mena:} Data curation, Investigation, Resources, Writing -- review and editing.
\textbf{Evrim B Turkbey:} Data curation, Resources, Writing -- review and editing.
\textbf{Jorge A. Carrasquillo:} Data curation, Resources, Writing -- review and editing.
\textbf{M. Liza Lindenberg:} Data curation, Resources, Writing -- review and editing.
\textbf{Charalampos S. Floudas:} Data curation, Resources, Writing -- review and editing.
\textbf{Rosandra N. Kaplan:} Data curation, Resources, Writing -- review and editing.
\textbf{Elizabeth M. Hill:} Data curation, Resources, Writing -- review and editing.
\textbf{Karel Pacak:} Data curation, Resources, Writing -- review and editing.
\textbf{Svetlana D. Pack:} Data curation, Resources, Writing -- review and editing.
\textbf{Frank I. Lin:} Data curation, Resources, Writing -- review and editing.
\textbf{Peter L. Choyke:} Data curation, Resources, Supervision, Writing -- review and editing.
\textbf{Baris Turkbey:} Investigation, Data curation, Validation, Supervision, Writing -- review and editing.
\textbf{Stephanie Harmon:} Conceptualization, Data curation,  Methodology, Supervision, Project administration, Writing -- review and editing.

\section*{Declaration of competing interest}
The authors declare that they have no known competing financial interests or personal relationships that could have appeared to influence the work reported in this paper.

\section*{Data and code availability}
The source code and all trained model weights are at \url{https://github.com/NIH-MIP/MM-PET-AI}. The institutional imaging data are available from the corresponding author upon reasonable request and subject to institutional approval. The public datasets used in this study are available from their original sources.

\bibliographystyle{cas-model2-names}
\bibliography{cas-refs}
\end{document}